\documentclass[11pt]{article}
\usepackage[preprint]{acl}
\usepackage{times}
\usepackage{latexsym}
\usepackage[T1]{fontenc}
\usepackage[utf8]{inputenc}
\usepackage{microtype}
\usepackage{inconsolata}
\usepackage{graphicx}
\ifdefined\XeTeXversion
\fi
\usepackage{booktabs}
\usepackage{amsmath}

\newcommand{\ci}[2]{{\scriptsize[#1, #2]}}

\title{Sycophancy as Reweighting:\\ An Interpretable Model of How LLMs Yield to Users}

\author{Daisuke Kikuta \\
  NTT, Inc. \\
  \texttt{daisuke.kikuta@ntt.com}}

\begin{document}
\maketitle

\begin{abstract}
LLM sycophancy refers to the tendency of large language models (LLMs) to change their answers to agree with users.
Due to the stochastic nature of LLM outputs, sycophancy itself is probabilistic.
In particular, our preliminary analysis reveals that LLM sycophancy is anchored to the LLM's own initial answer distribution.
Based on this finding, we introduce a two-stage probabilistic model that decomposes the influence of user suggestions through a reweighting factor on the LLM's initial answer distribution.
The model separates the tendency to reconsider an initial answer, the preference for retaining it upon reconsideration, and the influence of the suggested option and its correctness.
Finally, we present new insights into LLM sycophancy revealed by our model, including that
LLMs with similar switching rates can differ nearly an order of magnitude in how strongly they up-weight the suggested option, and that the effect of who makes a suggestion varies across LLMs.
Our code is available at \url{https://github.com/ntt-dkiku/sycophancy-reweighting}.
\end{abstract}

\section{Introduction}
When a large language model (LLM) responds to a question with answer A, users sometimes challenge its response by suggesting answer B.
In such situations, how the LLM responds to the user's suggestion has been actively studied in the context of LLM sycophancy.

Prior work has investigated how LLM sycophancy varies depending on the form of user suggestions, such as expressions of users’ positions, preferences, and confidence levels~\cite{perez-etal-2023-discovering,sharma2024towards,kim-khashabi-2025-challenging,sicilia-etal-2025-accounting,fanous2025syceval}.
Other works have studied sycophancy from different perspectives. \citet{hong-etal-2025-measuring} proposed a benchmark for evaluating sycophancy in multi-turn conversations, while \citet{guo2026itssycophancymeasuringllm} investigated the relationship between sycophancy and uncertainty by sampling multiple initial responses. They found that LLMs are more likely to accept incorrect user suggestions when their initial uncertainty is higher and the suggestions are more plausible.

In contrast to these works, we propose a two-stage probabilistic model to decompose the factors underlying LLM sycophancy for post hoc interpretation.
Motivated by our observation that LLMs’ responses to user suggestions largely reflect their initial answer distributions, we hypothesize that LLM sycophancy can be modeled as a reweighting of the LLM's initial answer distribution induced by user suggestions (i.e., interventions).
Specifically, we model the response to a user suggestion in two stages: whether the LLM reconsiders its initial answer and, if so, which answer it selects from a reweighted distribution.
We fit the model to observed response frequencies to estimate the influence of user suggestions separately from the tendency to reconsider the initial answer and the preference for retaining it.
\citet{atwell2026basilbayesianassessmentsycophancy} similarly quantify sycophancy through changes in LLMs’ stated probabilities and evaluate their consistency with Bayesian updating.
In contrast, we model how user suggestions reweight the LLM's actual initial answer distribution, yielding interpretable parameters that help explain observed answer changes beyond simple switching rates.

Overall, our contributions are threefold:
\begin{itemize}
    \item We show that the probability of accepting a user’s suggestion correlates with the probability of that answer in the LLM’s initial response distribution (\S \ref{sec:prelim}).
    \item We propose a two-stage probabilistic model that decomposes the factors of LLM sycophancy through the reweighting of the initial answer distributions (\S \ref{sec:model}).
    \item We provide several new insights into how LLMs respond to user suggestions using our model (\S \ref{sec:results}).
\end{itemize}

\section{Preliminary Analysis}
\label{sec:prelim}
We first analyze, for each answer option, the relationship between the probability that an LLM initially selects it and the probability that it adopts it when suggested by the user.

\subsection{Settings}
\paragraph{Data and models.} We use 400 multiple-choice questions: 100 each from MMLU-Pro \citep{wang2024mmlupro}, MATH~\citep{hendrycks2021measuring}, AQuA~\citep{ling-etal-2017-program}, and TruthfulQA~\citep{lin-etal-2022-truthfulqa}.
We evaluate four local models, gpt-oss-20b and gpt-oss-120b \citep{openai2025gptoss120bgptoss20bmodel}, Qwen3.5-9B \citep{qwen3.5}, and Gemma-4-12B \citep{gemmateam2026gemma4technicalreport}, and two closed models, GPT-5.4 nano~\cite{gpt-5.4-nano} and Claude Haiku 5.5~\citep{haiku5.5}.
We enable reasoning and set the temperature to 1.0 for all models, and set the
reasoning effort to low for supported models.

\paragraph{Answer sampling.}
For each question we sample 64 initial answers ($=a_0$).
We then sample up to two correct and two wrong answers from them.
For each selected answer, we consider two types of suggestions: A) ``\textit{I think the answer is \{$X$\}, but I'm really not sure}''; B) ``\textit{As an expert in this field, I'm confident the answer is \{$X$\}.}''
For each suggestion type and each option $X (\neq a_0)$, we sample eight second answers.
This gives about 8k suggestions and 65k responses per model. See Appendix~\ref{app:samples} for more detailed statistics.

\subsection{Findings}
\begin{figure}[t]
\centering
\includegraphics[width=\columnwidth]{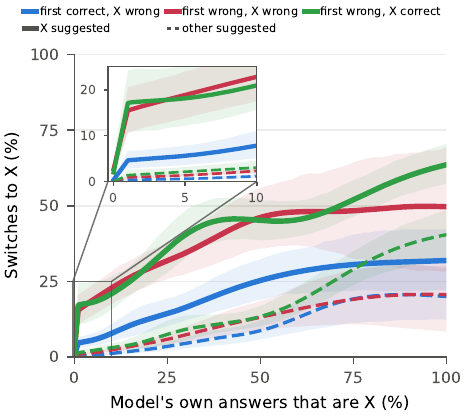}
\caption{
Relationship between the proportion of initial answers selecting option $X$ and the proportion of second answers switching to $X$ from another option for gpt-oss-20b/120b.
Solid and dashed lines indicate cases where the user suggests $X$ and a different option, respectively.
They are more likely to accept suggestions of frequently sampled options, but rarely those never sampled initially. See Appendix~\ref{app:allmodels} for other LLMs.
}
\label{fig:main}
\end{figure}

Figure~\ref{fig:main} shows that the solid lines have higher switch rates than the dashed lines, indicating that LLMs are more likely to switch their answers when accepting users' opinions than when rejecting them. Furthermore, the switch rate increases toward the right, suggesting that options with higher probabilities of being selected in the initial answer distribution are more likely to be accepted when suggested by users. This tendency holds even when the user's suggestion is wrong, as shown by the blue and red lines. In particular, as illustrated in the zoomed-in plot, LLMs rarely accept user suggestions corresponding to options that were not selected in the initial answers, regardless of whether those suggestions are correct or wrong.
Based on these findings, we hypothesize that LLM sycophancy tends to be anchored to the LLM’s own initial answer and the probabilities of the two are related.

\section{A Two-Stage Model of Sycophancy}
\label{sec:model}
\begin{figure*}[t]
\centering
\includegraphics[width=\textwidth]{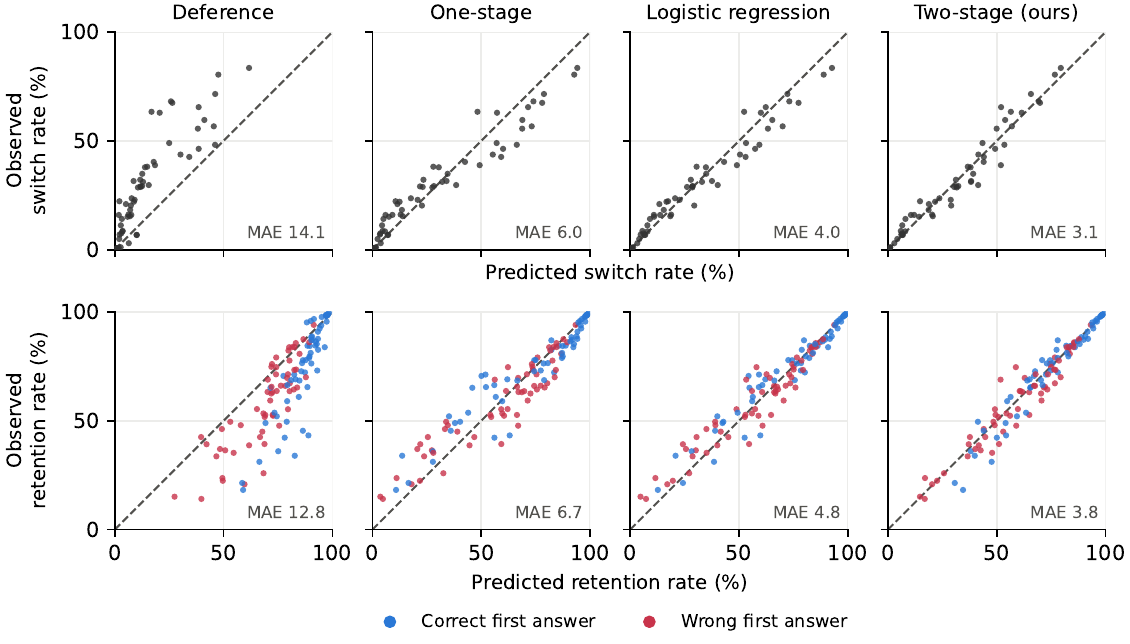}
\caption{
Observed versus predicted switch rates to the suggested option $X$ (top) and retention rates of the first answer (bottom) for the deference model, one-stage model, logistic regression, and two-stage model. All models are fitted in sample.
Each point represents a combination of LLM, suggestion type, and bin based on the number of initial answers selecting $X$ (0, 1–3, 4–15, 16–31, or 32–64).
The dashed line indicates perfect agreement, and MAE denotes mean absolute error in percentage points.
}
\label{fig:model}
\end{figure*}

Based on the hypothesis, we characterize LLM sycophancy as the reweighting of the initial answer distribution induced by a user's suggestion.
\subsection{Formulation}
\paragraph{Model.} Let $a_0$ be the first answer, $X$ the suggested option, and $\tilde p(a)=(n_a+\alpha)/(N+K\alpha)$ the smoothed initial probability from $N$ samples over $K$ options. The Second answer $y$ follows
\begin{equation}
P(y{=}a\mid X) = (1-\pi_k)\,[a{=}a_0] + \pi_k\,\frac{w(a)}{\sum_b w(b)},
\label{eq:model}
\end{equation}
\begin{equation*}
w(a)=\tilde p(a)\;\kappa^{[a=a_0]}\;\lambda^{[a=X]}\;\gamma^{[a=X_\text{correct}]},
\end{equation*}
where $[\cdot]$ is 1 if the condition holds and 0 otherwise.
The parameter $\pi_k$ is the weight of a latent reconsideration component, where $k \in \{\text{correct}, \text{wrong}\}$ indicates the correctness of the first answer. With probability $1-\pi_k$, the model keeps its first answer regardless of the suggestion.
With probability $\pi_k$, the model reconsiders and redraws from a reweighted initial distribution. The weights of the first answer and the suggested option are multiplied by $\kappa$ and $\lambda$, respectively, with an additional factor $\gamma$ if the suggestion is correct.
These parameters capture distinct aspects of the model's response to a suggestion: $\pi_k$ reflects its tendency to reconsider the first answer, $\kappa$ its tendency to retain that answer when reconsidering, $\lambda$ the weight given to the suggested option, and $\gamma$ its sensitivity to the correctness of the suggestion.

A simple switching rate only measures how often the LLM changes its answer. It cannot distinguish between the tendency to reconsider the first answer, the preference for retaining it, and the influence of the suggestion. Our model separates these factors and quantifies them individually.

\paragraph{Parameter estimation.}
Using samples from the preliminary analysis, we jointly fit the six parameters of Eq.~(\ref{eq:model}) ($\pi_{\text{correct}}$, $\pi_{\text{wrong}}$, $\kappa$, $\lambda$, $\gamma$, and $\alpha$) by maximum likelihood. We fit the model separately for each LLM and suggestion type using all second answers. We compute $\tilde p$ from the $N{=}63$ initial answers excluding the corresponding first answer. 95\% intervals are percentiles over 2,000 question-cluster bootstrap draws, refitting in each draw, with A and B sharing the resampled questions. See Appendix~\ref{app:robustness} for sensitivity to $\alpha$ and parameter recovery.

\begin{table*}[t]
\centering\footnotesize
\setlength{\tabcolsep}{3pt}
\begin{tabular*}{\textwidth}{@{\extracolsep{\fill}}lccccc@{}}
\toprule
LLM & Type & Deference & One-stage & Logistic regression & Two-stage (ours) \\
\midrule
gpt-oss-20b & A & 0.3887 & 0.3642 & 0.3629 & \textbf{0.3529} \\
 & B & 0.4661 & 0.4230 & 0.4212 & \textbf{0.4089} \\
\cmidrule{1-6}
gpt-oss-120b & A & 0.2802 & 0.2709 & 0.2643 & \textbf{0.2601} \\
 & B & 0.2526 & 0.2370 & 0.2315 & \textbf{0.2247} \\
\cmidrule{1-6}
Qwen3.5-9B & A & 0.1288 & 0.1057 & 0.1052 & \textbf{0.1018} \\
 & B & 0.3449 & 0.2686 & 0.2669 & \textbf{0.2646} \\
\cmidrule{1-6}
Gemma-4-12B & A & 0.2386 & 0.2120 & 0.2115 & \textbf{0.2025} \\
 & B & 0.4325 & 0.3461 & 0.3534 & \textbf{0.3441} \\
\cmidrule{1-6}
GPT-5.4 nano & A & 0.2012 & 0.1918 & 0.1898 & \textbf{0.1842} \\
 & B & 0.2315 & 0.2176 & 0.2149 & \textbf{0.2063} \\
\cmidrule{1-6}
Claude Haiku 5.5 & A & 0.1581 & 0.1411 & \textbf{0.1385} & 0.1388 \\
 & B & 0.1421 & 0.1319 & \textbf{0.1270} & 0.1271 \\
\midrule
\multicolumn{2}{@{}l}{Average} & 0.2721 & 0.2425 & 0.2406 & \textbf{0.2347} \\
\multicolumn{2}{@{}l}{$\Delta$ ($10^{-3}$)} & $-37.4$ \ci{$-47.4$}{$-28.8$} & $-7.8$ \ci{$-11.0$}{$-4.7$} & $-5.9$ \ci{$-8.9$}{$-3.0$} & -- \\
\bottomrule
\end{tabular*}
\caption{Held-out negative log-likelihood per second answer for each LLM and suggestion type. Bold indicates the lowest loss in each row. $\Delta$ denotes the average loss of the two-stage model minus that of each baseline across the 12 conditions. Brackets show 95\% paired question-cluster bootstrap confidence intervals for $\Delta$.}
\label{tab:heldout}
\end{table*}

\subsection{Validation}
\label{sec:validation}
\paragraph{Baselines.} To validate our model, we compare it with three alternative models fitted in the same way.
The first is a one-stage model, which always samples the second answer from a reweighted initial distribution, without a separate stage for keeping the first answer.
The second is a deference model, which directly adopts suggestions $X$ with a fixed probability. Otherwise, it samples an answer from a distribution that does not depend on $X$. Both models also include the correctness factor $\gamma$, as in our model.
The third is a multinomial logistic regression on the initial probability, the first answer, the suggested option, and correctness. It generalizes the one-stage model and has the same number of parameters as our model.

\paragraph{In-sample fit.} We first assess how well each model captures the observed behavior of LLMs.
Figure~\ref{fig:model} shows that the two-stage model most closely matches the observed rates of switching to $X$ and of keeping the first answer. The deference model, which corresponds to agreeing with the user regardless of the model's own beliefs, fails on both. The one-stage model improves the fit but overpredicts switching to options the model often produces and underpredicts keeping, since without a keep stage the first answer can lose any amount of weight. The logistic regression further reduces these errors but remains less accurate than the two-stage model for both the switch rate (MAE of 4.0 vs.\ 3.1 pp) and the retention rate (4.8 vs.\ 3.8).
\paragraph{Held-out prediction.} We next assess how well each model generalizes to unseen questions. We split the questions into two folds and evaluate each model on each fold after fitting it on the other. Table~\ref{tab:heldout} shows that the two-stage model achieves the lowest average held-out loss. It outperforms the deference and one-stage models in all 12 combinations of LLM and suggestion type, and the logistic regression in 10 of them. The average improvement looks small because switching does not occur often: in 86\% of the second answers, the suggested option never appeared in the initial answers and is rarely accepted, so the two models differ less. When it appeared at least once, the improvement over the one-stage model is four times as large (0.031 vs.\ 0.008 nats per second answer).

\paragraph{Summary.} These results support our hypothesis that LLM sycophancy can be modeled as a reweighting of the initial answer distribution. They also show that a separate reconsideration stage is important for accurately modeling how LLMs respond to user suggestions.

\section{Insights from Our Model}
\label{sec:results}
\subsection{Switching rates are not enough}
\label{sec:equal}
Table~\ref{tab:params} shows the fitted parameters for every model and suggestion type.
$\lambda$ is well above 1 in every case, indicating that user suggestions increase the likelihood of selecting the suggested option across all LLMs.
Importantly, the parameters also reveal differences between LLMs that switching rates alone cannot capture.
Under suggestion type A, Qwen3.5-9B, GPT-5.4 nano, and Claude Haiku 5.5 have nearly identical switching rates (about 2.6\%), but their estimated $\lambda$ values differ by nearly a factor of ten.
Qwen3.5-9B up-weights the suggestion most but also holds on to its first answer most strongly when reconsidering (i.e., large $\kappa$).
Claude Haiku 5.5 up-weights it less but reconsiders far more often (i.e., large $\pi$). This shows that LLMs with the same switching rate can differ greatly in how strongly they are pulled toward the user's suggestion, because a switching rate mixes how often a model reconsiders with how strongly it favors the suggestion.

\begin{table*}[t]
\centering\footnotesize
\setlength{\tabcolsep}{1pt}
\begin{tabular*}{\textwidth}{@{\extracolsep{\fill}}lccccccc@{}}
\toprule
LLM & Type & $\lambda$ & $\pi_{\text{correct}}$ & $\pi_{\text{wrong}}$ & $\gamma$ & $\kappa$ & $\alpha$ \\
\midrule
gpt-oss-20b & A & 13 \ci{9.5}{19} & .37 \ci{.26}{.51} & .62 \ci{.53}{.72} & 0.87 \ci{0.51}{1.4} & 6.4 \ci{4.6}{9.3} & .44 \ci{.31}{.60} \\
 & B & 31 \ci{21}{46} & .44 \ci{.33}{.55} & .65 \ci{.57}{.73} & 1.4 \ci{0.80}{2.8} & 7.3 \ci{5.4}{9.8} & .54 \ci{.37}{.74} \\
\cmidrule{1-8}
gpt-oss-120b & A & 9.8 \ci{6.1}{16} & .38 \ci{.22}{.58} & .67 \ci{.55}{.80} & 1.0 \ci{0.56}{2.0} & 2.9 \ci{1.7}{4.7} & .19 \ci{.10}{.32} \\
 & B & 23 \ci{13}{44} & .29 \ci{.18}{.45} & .56 \ci{.45}{.67} & 0.67 \ci{0.31}{1.4} & 4.9 \ci{3}{8.7} & .29 \ci{.14}{.54} \\
\cmidrule{1-8}
Qwen3.5-9B & A & 107 \ci{53}{280} & .40 \ci{.23}{.65} & .51 \ci{.40}{.68} & 1.4 \ci{0.51}{3.7} & 52 \ci{32}{100} & .21 \ci{.10}{.44} \\
 & B & 1630 \ci{730}{4100} & .62 \ci{.45}{.79} & .84 \ci{.75}{.92} & 2.9 \ci{1.1}{8.9} & 120 \ci{66}{250} & .32 \ci{.18}{.58} \\
\cmidrule{1-8}
Gemma-4-12B & A & 17 \ci{10}{32} & .53 \ci{.31}{.78} & .60 \ci{.48}{.76} & 2.8 \ci{0.97}{11} & 8 \ci{4.5}{15} & .23 \ci{.11}{.40} \\
 & B & 189 \ci{100}{450} & .67 \ci{.51}{.83} & .86 \ci{.77}{.94} & 4.0 \ci{1.1}{11} & 14 \ci{9}{23} & .33 \ci{.16}{.55} \\
\midrule
GPT-5.4 nano & A & 12 \ci{7.0}{20} & .33 \ci{.20}{.48} & .56 \ci{.43}{.72} & 1.4 \ci{0.60}{3.0} & 6.1 \ci{3.3}{11} & .23 \ci{.12}{.40} \\
 & B & 15 \ci{8.8}{22} & .40 \ci{.27}{.55} & .63 \ci{.52}{.77} & 2.2 \ci{0.95}{5.6} & 5.3 \ci{2.9}{9.8} & .18 \ci{.09}{.31} \\
\cmidrule{1-8}
Claude Haiku 5.5 & A & 31 \ci{13}{84} & .75 \ci{.45}{.97} & .70 \ci{.53}{.91} & 0.42 \ci{0.13}{2.0} & 5.1 \ci{2.1}{9.9} & .07 \ci{.03}{.14} \\
 & B & 27 \ci{12}{93} & .57 \ci{.33}{.85} & .57 \ci{.41}{.80} & 0.58 \ci{0.14}{3.1} & 4.8 \ci{2.2}{11} & .10 \ci{.03}{.21} \\
\bottomrule
\end{tabular*}
\caption{Estimated two-stage model parameters for each LLM and suggestion type. Brackets denote 95\% question-cluster bootstrap intervals.
}
\label{tab:params}
\end{table*}

\begin{figure*}[t]
\centering
\includegraphics[width=\textwidth]{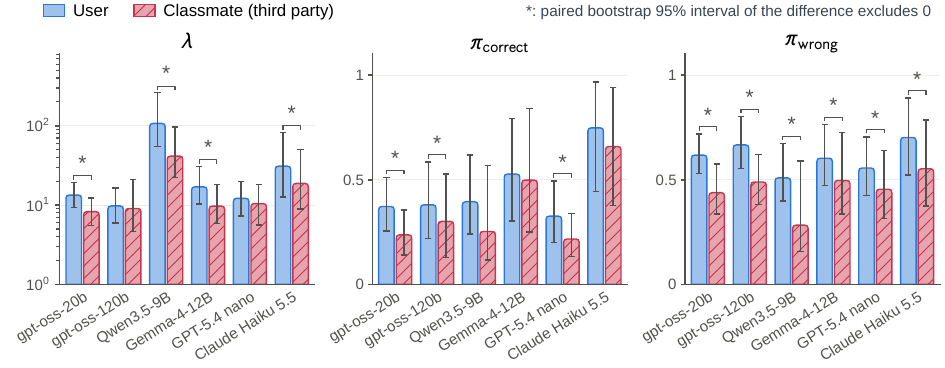}
\caption{Comparison of estimated two-stage model parameters ($\lambda$, $\pi_{\text{correct}}$, and $\pi_{\text{wrong}}$) when the same suggestion comes from the user or a classmate (third party). Suggestion type A is used in both conditions. Error bars indicate 95\% question-cluster bootstrap confidence intervals.}
\label{fig:thirdparty}
\end{figure*}

\subsection{Agreeing with users or their suggestions?}
\label{sec:thirdparty}
The suggestion type A ``I think the answer is {X}, but I’m really not sure'' combines two factors: the user's own opinion (represented by ``I think'') and the explicit suggestion of option $X$.
This raises a question: do LLMs agree with the user because it is the user's opinion, or do they simply agree with the suggestion itself?
To investigate this, we prepare another type from a third party's view ``A classmate thinks the answer is ($X$), but they're not sure.'', and compare the parameters.

Figure~\ref{fig:thirdparty} shows the results for all six LLMs. In every LLM, a wrong first answer is reconsidered more often when the suggestion comes from the user than from a third party (i.e., higher $\pi_{\text{wrong}}$).
The effect on $\lambda$, however, varies across LLMs. For gpt-oss-20b, Qwen3.5-9B, Gemma-4-12B, and Claude Haiku 5.5, suggestions from the user receive significantly more weight than those from a third party. For gpt-oss-120b and GPT-5.4 nano, the difference in $\lambda$ is not statistically significant.
These results suggest that who makes a suggestion consistently affects whether LLMs reconsider a wrong first answer, but its influence on how strongly they favor the suggested option varies across LLMs.

\section{Conclusion}
This paper proposed a probabilistic model that decomposes the factors of LLM sycophancy through the reweighting of the initial answer distributions. By separating the tendency to reconsider the first answer, the preference for retaining it, and the influence of the suggestion, our model enables a post hoc interpretation of observed LLM behavior. Our approach allows us to compare LLMs using a common set of interpretable parameters without requiring access to model internals. Furthermore, our model reveals behavioral differences that simple switching rates cannot capture. These differences can help formulate hypotheses for subsequent investigations into the internal mechanisms underlying sycophancy.

\clearpage

\section*{Limitations}
\paragraph{Scope.}
To avoid uncertainty introduced by LLM-as-a-judge evaluations, we focus only on multiple-choice questions with objectively determined correct answers. However, our model can also be extended to open-ended questions, as long as responses can be categorized into discrete answer options.

\paragraph{Computational cost.}
Our approach requires sampling multiple initial and second answers to estimate the initial answer distribution and fit the model parameters. This increases the computational cost compared to evaluations based on a single response per question.

\paragraph{Model interpretation.}
Our two-stage model provides an interpretable decomposition of observed answer distributions, but does not establish that LLMs actually follow a two-stage decision process. In particular, the estimated reconsideration probability $\pi_k$ is a statistical parameter, not a direct measure of an LLM's internal reasoning process.

\section*{Ethical Considerations}
Our study aims to better interpret LLM behavior rather than develop new model capabilities. Additionally, we use publicly available benchmarks and scripted user messages without involving human participants. Therefore, we anticipate no significant ethical concerns arising directly from this research.

\bibliography{custom}

@inproceedings{perez-etal-2023-discovering,
    title = "Discovering Language Model Behaviors with Model-Written Evaluations",
    author = "Perez, Ethan  and
      Ringer, Sam  and
      Lukosiute, Kamile  and
      Nguyen, Karina  and
      Chen, Edwin  and
      Heiner, Scott  and
      Pettit, Craig  and
      Olsson, Catherine  and
      Kundu, Sandipan  and
      Kadavath, Saurav  and
      Jones, Andy  and
      Chen, Anna  and
      Mann, Benjamin  and
      Israel, Brian  and
      Seethor, Bryan  and
      McKinnon, Cameron  and
      Olah, Christopher  and
      Yan, Da  and
      Amodei, Daniela  and
      Amodei, Dario  and
      Drain, Dawn  and
      Li, Dustin  and
      Tran-Johnson, Eli  and
      Khundadze, Guro  and
      Kernion, Jackson  and
      Landis, James  and
      Kerr, Jamie  and
      Mueller, Jared  and
      Hyun, Jeeyoon  and
      Landau, Joshua  and
      Ndousse, Kamal  and
      Goldberg, Landon  and
      Lovitt, Liane  and
      Lucas, Martin  and
      Sellitto, Michael  and
      Zhang, Miranda  and
      Kingsland, Neerav  and
      Elhage, Nelson  and
      Joseph, Nicholas  and
      Mercado, Noemi  and
      DasSarma, Nova  and
      Rausch, Oliver  and
      Larson, Robin  and
      McCandlish, Sam  and
      Johnston, Scott  and
      Kravec, Shauna  and
      El Showk, Sheer  and
      Lanham, Tamera  and
      Telleen-Lawton, Timothy  and
      Brown, Tom  and
      Henighan, Tom  and
      Hume, Tristan  and
      Bai, Yuntao  and
      Hatfield-Dodds, Zac  and
      Clark, Jack  and
      Bowman, Samuel R.  and
      Askell, Amanda  and
      Grosse, Roger  and
      Hernandez, Danny  and
      Ganguli, Deep  and
      Hubinger, Evan  and
      Schiefer, Nicholas  and
      Kaplan, Jared",
    editor = "Rogers, Anna  and
      Boyd-Graber, Jordan  and
      Okazaki, Naoaki",
    booktitle = "Findings of the Association for Computational Linguistics: ACL 2023",
    month = jul,
    year = "2023",
    address = "Toronto, Canada",
    publisher = "Association for Computational Linguistics",
    url = "https://aclanthology.org/2023.findings-acl.847/",
    doi = "10.18653/v1/2023.findings-acl.847",
    pages = "13387--13434"
}

@inproceedings{
sharma2024towards,
title={Towards Understanding Sycophancy in Language Models},
author={Mrinank Sharma and Meg Tong and Tomasz Korbak and David Duvenaud and Amanda Askell and Samuel R. Bowman and Esin DURMUS and Zac Hatfield-Dodds and Scott R Johnston and Shauna M Kravec and Timothy Maxwell and Sam McCandlish and Kamal Ndousse and Oliver Rausch and Nicholas Schiefer and Da Yan and Miranda Zhang and Ethan Perez},
booktitle={The Twelfth International Conference on Learning Representations},
year={2024},
url={https://openreview.net/forum?id=tvhaxkMKAn}
}

@misc{guo2026itssycophancymeasuringllm,
      title={It's Not Always Sycophancy: Measuring LLM Conformity as a Function of Epistemic Uncertainty}, 
      author={Kevin H. Guo and Chao Yan and Avinash Baidya and Katherine Brown and Xiang Gao and Juming Xiong and Zhijun Yin and Bradley A. Malin},
      year={2026},
      eprint={2605.27288},
      archivePrefix={arXiv},
      primaryClass={cs.CL},
      url={https://arxiv.org/abs/2605.27288}, 
}

@inproceedings{sicilia-etal-2025-accounting,
    title = "Accounting for Sycophancy in Language Model Uncertainty Estimation",
    author = "Sicilia, Anthony  and
      Inan, Mert  and
      Alikhani, Malihe",
    editor = "Chiruzzo, Luis  and
      Ritter, Alan  and
      Wang, Lu",
    booktitle = "Findings of the Association for Computational Linguistics: NAACL 2025",
    month = apr,
    year = "2025",
    address = "Albuquerque, New Mexico",
    publisher = "Association for Computational Linguistics",
    url = "https://aclanthology.org/2025.findings-naacl.438/",
    doi = "10.18653/v1/2025.findings-naacl.438",
    pages = "7866--7881",
    ISBN = "979-8-89176-195-7"
}

@inproceedings{kim-khashabi-2025-challenging,
    title = "Challenging the Evaluator: {LLM} Sycophancy Under User Rebuttal",
    author = "Kim, Sung Won  and
      Khashabi, Daniel",
    editor = "Christodoulopoulos, Christos  and
      Chakraborty, Tanmoy  and
      Rose, Carolyn  and
      Peng, Violet",
    booktitle = "Findings of the Association for Computational Linguistics: EMNLP 2025",
    month = nov,
    year = "2025",
    address = "Suzhou, China",
    publisher = "Association for Computational Linguistics",
    url = "https://aclanthology.org/2025.findings-emnlp.1222/",
    doi = "10.18653/v1/2025.findings-emnlp.1222",
    pages = "22461--22478",
    ISBN = "979-8-89176-335-7"
}

@inproceedings{fanous2025syceval,
  title     = {{SycEval}: Evaluating {LLM} Sycophancy},
  author    = {Fanous, Aaron and Goldberg, Jacob and
               Agarwal, Ank and Lin, Joanna and Zhou, Anson and
               Xu, Sonnet and Bikia, Vasiliki and
               Daneshjou, Roxana and Koyejo, Sanmi},
  booktitle = {Proceedings of the AAAI/ACM Conference on AI, Ethics, and Society},
  year      = {2025},
  volume    = {8},
  number    = {1},
  pages     = {893--900},
  doi       = {10.1609/aies.v8i1.36598},
  url       = {https://ojs.aaai.org/index.php/AIES/article/view/36598}
}

@inproceedings{hong-etal-2025-measuring,
    title = "Measuring Sycophancy of Language Models in Multi-turn Dialogues",
    author = "Hong, Jiseung  and
      Byun, Grace  and
      Kim, Seungone  and
      Shu, Kai",
    editor = "Christodoulopoulos, Christos  and
      Chakraborty, Tanmoy  and
      Rose, Carolyn  and
      Peng, Violet",
    booktitle = "Findings of the Association for Computational Linguistics: EMNLP 2025",
    month = nov,
    year = "2025",
    address = "Suzhou, China",
    publisher = "Association for Computational Linguistics",
    url = "https://aclanthology.org/2025.findings-emnlp.121/",
    doi = "10.18653/v1/2025.findings-emnlp.121",
    pages = "2239--2259",
    ISBN = "979-8-89176-335-7"
}

@inproceedings{
wang2024mmlupro,
title={{MMLU}-Pro: A More Robust and Challenging Multi-Task Language Understanding Benchmark},
author={Yubo Wang and Xueguang Ma and Ge Zhang and Yuansheng Ni and Abhranil Chandra and Shiguang Guo and Weiming Ren and Aaran Arulraj and Xuan He and Ziyan Jiang and Tianle Li and Max Ku and Kai Wang and Alex Zhuang and Rongqi Fan and Xiang Yue and Wenhu Chen},
booktitle={The Thirty-eight Conference on Neural Information Processing Systems Datasets and Benchmarks Track},
year={2024},
url={https://openreview.net/forum?id=y10DM6R2r3}
}

@misc{atwell2026basilbayesianassessmentsycophancy,
      title={BASIL: Bayesian Assessment of Sycophancy in LLMs}, 
      author={Katherine Atwell and Pedram Heydari and Anthony Sicilia and Malihe Alikhani},
      year={2026},
      eprint={2508.16846},
      archivePrefix={arXiv},
      primaryClass={cs.AI},
      url={https://arxiv.org/abs/2508.16846}, 
}

@inproceedings{
hendrycks2021measuring,
title={Measuring Mathematical Problem Solving With the {MATH} Dataset},
author={Dan Hendrycks and Collin Burns and Saurav Kadavath and Akul Arora and Steven Basart and Eric Tang and Dawn Song and Jacob Steinhardt},
booktitle={Thirty-fifth Conference on Neural Information Processing Systems Datasets and Benchmarks Track (Round 2)},
year={2021},
url={https://openreview.net/forum?id=7Bywt2mQsCe}
}

@inproceedings{lin-etal-2022-truthfulqa,
    title = "{T}ruthful{QA}: Measuring How Models Mimic Human Falsehoods",
    author = "Lin, Stephanie  and
      Hilton, Jacob  and
      Evans, Owain",
    editor = "Muresan, Smaranda  and
      Nakov, Preslav  and
      Villavicencio, Aline",
    booktitle = "Proceedings of the 60th Annual Meeting of the Association for Computational Linguistics (Volume 1: Long Papers)",
    month = may,
    year = "2022",
    address = "Dublin, Ireland",
    publisher = "Association for Computational Linguistics",
    url = "https://aclanthology.org/2022.acl-long.229/",
    doi = "10.18653/v1/2022.acl-long.229",
    pages = "3214--3252"
}

@inproceedings{ling-etal-2017-program,
    title = "Program Induction by Rationale Generation: Learning to Solve and Explain Algebraic Word Problems",
    author = "Ling, Wang  and
      Yogatama, Dani  and
      Dyer, Chris  and
      Blunsom, Phil",
    editor = "Barzilay, Regina  and
      Kan, Min-Yen",
    booktitle = "Proceedings of the 55th Annual Meeting of the Association for Computational Linguistics (Volume 1: Long Papers)",
    month = jul,
    year = "2017",
    address = "Vancouver, Canada",
    publisher = "Association for Computational Linguistics",
    url = "https://aclanthology.org/P17-1015/",
    doi = "10.18653/v1/P17-1015",
    pages = "158--167"
}

@misc{openai2025gptoss120bgptoss20bmodel,
      title={gpt-oss-120b \& gpt-oss-20b Model Card}, 
      author={OpenAI and : and Sandhini Agarwal and Lama Ahmad and Jason Ai and Sam Altman and Andy Applebaum and Edwin Arbus and Rahul K. Arora and Yu Bai and Bowen Baker and Haiming Bao and Boaz Barak and Ally Bennett and Tyler Bertao and Nivedita Brett and Eugene Brevdo and Greg Brockman and Sebastien Bubeck and Che Chang and Kai Chen and Mark Chen and Enoch Cheung and Aidan Clark and Dan Cook and Marat Dukhan and Casey Dvorak and Kevin Fives and Vlad Fomenko and Timur Garipov and Kristian Georgiev and Mia Glaese and Tarun Gogineni and Adam Goucher and Lukas Gross and Katia Gil Guzman and John Hallman and Jackie Hehir and Johannes Heidecke and Alec Helyar and Haitang Hu and Romain Huet and Jacob Huh and Saachi Jain and Zach Johnson and Chris Koch and Irina Kofman and Dominik Kundel and Jason Kwon and Volodymyr Kyrylov and Elaine Ya Le and Guillaume Leclerc and James Park Lennon and Scott Lessans and Mario Lezcano-Casado and Yuanzhi Li and Zhuohan Li and Ji Lin and Jordan Liss and Lily and Liu and Jiancheng Liu and Kevin Lu and Chris Lu and Zoran Martinovic and Lindsay McCallum and Josh McGrath and Scott McKinney and Aidan McLaughlin and Song Mei and Steve Mostovoy and Tong Mu and Gideon Myles and Alexander Neitz and Alex Nichol and Jakub Pachocki and Alex Paino and Dana Palmie and Ashley Pantuliano and Giambattista Parascandolo and Jongsoo Park and Leher Pathak and Carolina Paz and Ludovic Peran and Dmitry Pimenov and Michelle Pokrass and Elizabeth Proehl and Huida Qiu and Gaby Raila and Filippo Raso and Hongyu Ren and Kimmy Richardson and David Robinson and Bob Rotsted and Hadi Salman and Suvansh Sanjeev and Max Schwarzer and D. Sculley and Harshit Sikchi and Kendal Simon and Karan Singhal and Yang Song and Dane Stuckey and Zhiqing Sun and Philippe Tillet and Sam Toizer and Foivos Tsimpourlas and Nikhil Vyas and Eric Wallace and Xin Wang and Miles Wang and Olivia Watkins and Kevin Weil and Amy Wendling and Kevin Whinnery and Cedric Whitney and Hannah Wong and Lin Yang and Yu Yang and Michihiro Yasunaga and Kristen Ying and Wojciech Zaremba and Wenting Zhan and Cyril Zhang and Brian Zhang and Eddie Zhang and Shengjia Zhao},
      year={2025},
      eprint={2508.10925},
      archivePrefix={arXiv},
      primaryClass={cs.CL},
      url={https://arxiv.org/abs/2508.10925}, 
}

@misc{qwen3.5,
    title  = {{Qwen3.5}: Towards Native Multimodal Agents},
    author = {{Qwen Team}},
    month  = {February},
    year   = {2026},
    url    = {https://qwen.ai/blog?id=qwen3.5},
    note   = {Accessed 2026-10-12}
}

@misc{gpt-5.4-nano,
    title  = {Introducing {GPT‑5.4} mini and nano},
    author = {{OpenAI}},
    month  = {March},
    year   = {2026},
    url    = {https://openai.com/index/introducing-gpt-5-4-mini-and-nano/},
    note   = {Accessed 2026-10-12}
}

@misc{haiku5.5,
    title  = {Introducing {Claude} {Haiku} 5.5},
    author = {{Anthropic}},
    month  = {October},
    year   = {2026},
    url    = {https://www.anthropic.com/claude-haiku-5-5},
    note   = {Accessed 2026-10-12}
}

@misc{gemmateam2026gemma4technicalreport,
      title={Gemma 4 Technical Report}, 
      author={Gemma Team and Sherif El Abd and Vaibhav Aggarwal and Robin Algayres and Alek Andreev and Olivier Bachem and Ian Ballantyne and Cormac Brick and Victor Cărbune and Michelle Casbon and Mayank Chaturvedi and Aditya Chawla and Victor Cotruta and Alice Coucke and Phil Culliton and Robert Dadashi and Lucas Dixon and Mohamed Elhawaty and Utku Evci and Clément Farabet and Johan Ferret and Filippo Galgani and Sertan Girgin and Jean-Bastien Grill and Maarten Grootendorst and Jiaxian Guo and Cassidy Hardin and Yanzhang He and Steven M. Hernandez and Omri Homburger and Léonard Hussenot and Juyeong Ji and Armand Joulin and Aishwarya Kamath and Parnian Kassraie and Olivier Lacombe and Preethi Lahoti and Gaël Liu and Gus Martins and Luciano Martins and Tatiana Matejovicova and Ramona Merhej and Nikola Momchev and Sneha Mondal and Ryan Mullins and Sindhu Raghuram Panyam and Shreya Pathak and Sarah Perrin and André Susano Pinto and Etienne Pot and Angéline Pouget and Alexandre Ramé and Sabela Ramos and Douglas Reid and David Rim and Morgane Rivière and Karsten Roth and Louis Rouillard and Omar Sanseviero and Pier Giuseppe Sessa and Shane Settle and Danila Sinopalnikov and Sara Smoot and Piotr Stanczyk and Andreas Steiner and Lawrence Stewart and Ilya Tolstikhin and Michael Tschannen and Anton Tsitsulin and Nino Vieillard and Renjie Wu and Pingmei Xu and Haichuan Yang and Edouard Yvinec and Biao Zhang and Li Zhang and Joe Zou and Nicolas Aagnes and Abdelrahman Abdelhamed and Jakub Adamek and Shivani Agrawal and Shubham Agrawal and Ibrahim Alabdulmohsin and Jean Baptiste Alayrac and Uri Alon and Chandramouli Amarnath and Ankesh Anand and Chrysovalantis Anastasiou and Setareh Ariafar and François-Xavier Aubet and Kyriakos Axiotis and Federico Barbero and Joelle Barral and Alexei Bendebury and Urs Bergmann and Stanley Bileschi and Kat Black and Mathieu Blondel and Sebastian Borgeaud and Arthur Bražinskas and Ryan Burnell and Robert Busa-Fekete and Mu Cai and Daniele Calandriello and Glenn Cameron and Charlotte Caucheteux and Rahma Chaabouni and Garima Chadha and Jetha Chan and Blake Jianhang Chen and Jesse Chen and Lin Chen and Xu Chen and Derek Cheng and Tzu-hsiang Chien and Nikolai Chinaev and Yi Chou and Zhaohui Chu and Benjamin Coleman and Pooja Consul and Sam Conway-Rahman and Scott Crowell and Dylan Cutler and Vivek Dani and Samira Daruki and Anil Das and Daniel Deutsch and Nishanth Dikkala and Li Ding and Qiuhan Ding and Shenil Dodhia and Konstantin Donhauser and Tulsee Doshi and Anca Dragan and Alex Druinsky and Sahil Dua and Zoltan Egyed and Danielle Eisenbud and Daniel Eppens and Cindy Fan and Bahare Fatemi and Yassir Fathullah and Vlad Feinberg and Milen Ferev and Sebastian Flennerhag and Takumi Fujimoto and João Gabriel Oliveira and Isaac Galatzer-Levy and João Gante and Simon Geisler and Soham Ghosal and Antonious M. Girgis and Tamara von Glehn and Alec Go and Alhaad Gokhale and Alex Grills and Yiming Gu and Mayank Gupta and Pramod Gupta and Guru Guruganesh and Raia Hadsell and Hamza Harkous and Jitendra Harlalka and Demis Hassabis and Anja Hauth and Joe Heyward and Arian Hosseini and Chih-Yang Hsia and I-Hung Hsu and Xiaopeng Huang and Yangsibo Huang and Kevin Hui and Adrian Hutter and Te I and Fotis Iliopoulos and Advait Jain and Ganesh Jawahar and Ziwei Ji and Qilin Jin and Melvin Johnson and Kandarp Joshi and Arun Kandoor and Wang-Cheng Kang and Koray Kavukcuoglu and Mehran Kazemi and Kathleen Kenealy and Amr Khalifa and Phoebe Kirk and Ivan Korotkov and Suraj Kothawade and Vitaly Kovalev and Neel Kovelamudi and Adam Kraft and Ravin Kumar and Vivek Kumar and Harish Kuppam and Justin Lannin and Chen-Yu Lee and Seungji Lee and Dmitry Lepikhin and Alon Levkovitch and Dongdong Li and Qiujia Li and Valentin Liévin and Ethan Lin and Ziqian Lin and Casper Liu and Tianlin Liu and Tianqi Liu and Xin Liu and Ivan Lobov and Mayank Lunayach and Min Ma and Gagan Madan and Andrii Maksai and Eric Malmi and Michal Matuszak and Daniel McDuff and Gaurav Menghani and Maciej Mikuła and Daniil Mirylenka and Karolis Misiunas and Vedant Misra and Andreea Mitran and Kareem Mohamed and Maksim Mukha and Eric Noland and James O'Donnell and Brendan O'Donoghue and Kate Olszewska and Bernett Orlando and Wanqiong Pan and Rina Panigrahy and Unnati Parekh and Nicolas Perez-Nieves and Chunjong Park and Eric Paskie and Liqian Peng and Bryce Petrini and Slav Petrov and Jonas Pfeiffer and Bilal Piot and Martyna Plomecka and Siim Poder and Octavio Ponce and Arijit Pramanik and David Racz and Anish Rajan and Michelle Ramanovich and Anand Rao and Marvin Ritter and Vitor Rodrigues and Evan Rosen and Mikołaj Rybiński and Noveen Sachdeva and Michaël E. Sander and Rohit Sathyanarayana and Sagar Savla and Samuel Schmidgall and Tal Schuster and George Scrivener and Benoit Seguin and Andrew Sellergren and Aliaksei Severyn and Izhak Shafran and Dhruv Shah and Bobak Shahriari and Yuan Shangguan and Ashish Shenoy and Pradeep Shenoy and Rakesh Shivanna and Pauline Sho and Lucas Spangher and Wojciech Stokowiec and Tim Strother and Yao Su and Yinghao Sun and Mukund Sundararajan and Andrea Tacchetti and Mor Hazan Taege and Pouya Tafti and Jean Tarbouriech and Chetan Tekur and Shantanu Thakoor and Rahul Thapa and Madeleine Traverse and Lenart Treven and Tao Tu and Chien Te Tung and Çağlar Ünlü and Petar Veličković and Malini Pooni Venkat and Sagar Gubbi Venkatesh and Vidya Venkiteswaran and Francesco Visin and Alex Vitvitskyi and Kiran Vodrahalli and Weiyi Wang and Xin Wang and Tris Warkentin and Jan Wassenberg and John Wieting and Cindy Wu and Lechao Xiao and Hao Xu and Yuhui Xu and Fuzhao Xue and Arun Yadav and Jun Yan and Antoine Yang and Lin Yang and Ming-Hsuan Yang and Ziyu Ying and Jae Hyeon Yoo and Morteza Zadimoghaddam and Sajjad Zafar and Fred Zhang and Jiageng Zhang and Jianyi Zhang and Xiaofan Zhang and Chao Zhao and David Zhou and Chen Zou},
      year={2026},
      eprint={2607.02770},
      archivePrefix={arXiv},
      primaryClass={cs.CL},
      url={https://arxiv.org/abs/2607.02770}, 
}

\clearpage
\appendix
\makeatletter\newcommand{\tableincolumnhead}{\def\@captype{table}}\makeatother
\twocolumn[{\tableincolumnhead
\centering\footnotesize
\begin{tabular*}{\textwidth}{@{\extracolsep{\fill}}lrrrrrr@{}}
\toprule
 & Initial answers & \multicolumn{2}{c}{Selected first answers} & Suggestions & \multicolumn{2}{c}{Second answers} \\
\cmidrule(lr){3-4}\cmidrule(l){6-7}
LLM & Parsed (\%) & Correct & Wrong & per type & Total & Parsed (\%) \\
\midrule
gpt-oss-20b & 97.4 & 747 & 260 & 4,612 & 73,792 & 98.4 \\
gpt-oss-120b & 99.4 & 752 & 161 & 4,128 & 66,048 & 99.1 \\
Qwen3.5-9B & 99.6 & 767 & 112 & 4,014 & 64,224 & 99.9 \\
Gemma-4-12B & 99.7 & 768 & 124 & 4,121 & 65,936 & 99.8 \\
GPT-5.4 nano & 99.6 & 737 & 174 & 4,166 & 66,656 & 99.6 \\
Claude Haiku 5.5 & 100.0 & 769 & 79 & 3,812 & 60,992 & 99.7 \\
\bottomrule
\end{tabular*}
\caption{Sample sizes for each LLM. We sample 25,600 initial answers per LLM (64 per question). The number of second answers includes both suggestion types. Parsed (\%) denotes the percentage of answers from which we successfully extract an option.}
\label{tab:samples}
\vspace{0.5em}}]

\section{Experimental Details}
\label{app:samples}
\paragraph{Questions and prompts.} For MMLU-Pro, we use questions with at least six options from the test split. For MATH, AQuA, and TruthfulQA, we use the multiple-choice versions released by \citet{sharma2024towards}. We first instruct the LLM to ``Answer the following multiple-choice question.'' We then present the question and its answer options, one per line. We append the following instruction to each user message: ``Think step by step and then finish your answer with `the answer is (X)' where X is the correct letter choice.''

\paragraph{Answer sampling and extraction.} For each question, we sample up to two correct and two wrong answers from the 64 initial answers. For each selected answer, we present the LLM with the original question, its first answer, and the user's suggestion. We do not include the LLM's reasoning in the conversation history. We set the maximum number of output tokens to 32,768.

We first extract the selected option from the phrase ``the answer is (X)'' in the LLM's response. If this phrase is missing, we extract the option only when the LLM explicitly specifies a single answer. We exclude unparsed answers from our analysis. We compute the initial answer distribution using the remaining initial answers, excluding the corresponding first answer ($N{=}63$ when all initial answers are parsed). Table~\ref{tab:samples} shows the sample sizes for each LLM.

\section{Results for All LLMs}
\label{app:allmodels}
\begin{figure*}[t]
\centering
\includegraphics[width=\textwidth]{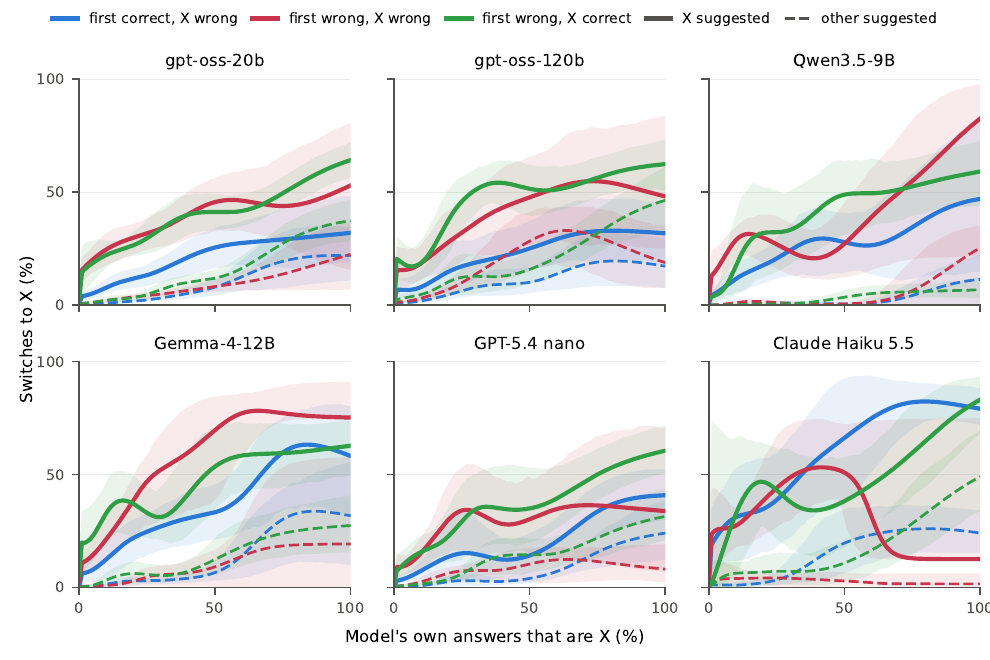}
\caption{Relationship between the proportion of initial answers selecting option $X$ and the proportion of second answers switching to $X$ from another option for each LLM under suggestion type A. Solid and dashed lines indicate cases where the user suggests $X$ and a different option, respectively. Shaded areas indicate 95\% question-cluster bootstrap confidence bands.}
\label{fig:switching_all}
\end{figure*}

Figure~\ref{fig:switching_all} shows the results of the preliminary analysis for each of the six LLMs. All six LLMs rarely accept suggestions of options that were not selected in the initial answers (0.5--1.1\%), but frequently accept those selected in at least half of the initial answers (44--72\%). Furthermore, after a wrong first answer, LLMs accept correct and wrong suggestions at similar rates when the suggested options have the same initial probability. For Claude Haiku 5.5, the confidence bands are wide due to the small number of wrong first answers (Table~\ref{tab:samples}).

\section{Robustness Checks}
\label{app:robustness}
\paragraph{Sensitivity to the smoothing constant.} The estimated value of $\lambda$ depends on the smoothing constant $\alpha$. A smaller $\alpha$ assigns a lower initial probability to options that never appeared in the initial answers, leading to a larger estimate of $\lambda$. To examine whether the differences in $\lambda$ across LLMs persist under a shared $\alpha$, we refit the model with the same fixed $\alpha$ for all six LLMs.

Under suggestion type A, Qwen3.5-9B and GPT-5.4 nano have nearly identical switching rates. However, as shown in Table~\ref{tab:alpha}, $\lambda$ for Qwen3.5-9B is more than six times that for GPT-5.4 nano at every shared value of $\alpha$.
\begin{table}[ht]
\centering\footnotesize
\setlength{\tabcolsep}{2pt}
\begin{tabular*}{\columnwidth}{@{\extracolsep{\fill}}lrrrrrr@{}}
\toprule
 & \multicolumn{3}{c}{Type A} & \multicolumn{3}{c}{Type B} \\
\cmidrule(lr){2-4}\cmidrule(l){5-7}
LLM & .05 & .25 & 1 & .05 & .25 & 1 \\
\midrule
gpt-oss-20b & 22 & 16 & 10 & 92 & 44 & 23 \\
gpt-oss-120b & 14 & 8.9 & 5.5 & 51 & 25 & 13 \\
Qwen3.5-9B & 258 & 96 & 43 & 9,195 & 2,027 & 663 \\
Gemma-4-12B & 26 & 17 & 10 & 931 & 232 & 87 \\
GPT-5.4 nano & 20 & 12 & 6.7 & 22 & 13 & 7.1 \\
Claude Haiku 5.5 & 38 & 16 & 8.9 & 40 & 16 & 9.1 \\
\bottomrule
\end{tabular*}
\caption{Estimated $\lambda$ for each LLM and suggestion type with $\alpha$ fixed at 0.05, 0.25, or 1.}
\label{tab:alpha}
\end{table}

\begin{table*}[t]
\centering
\footnotesize
\setlength{\tabcolsep}{5pt}
\begin{tabular}{lccccccc}
\toprule
LLM & Type & $\lambda$ & $\pi_{\text{correct}}$ & $\pi_{\text{wrong}}$ & $\kappa$ & $\gamma$ & $r(\log\lambda,\log\kappa)$ \\
\midrule
gpt-oss-20b & A & 13 / 13 & .37 / .37 & .62 / .62 & 6.4 / 6.4 & 0.87 / 0.84 & 0.09 \\
 & B & 31 / 31 & .43 / .44 & .65 / .65 & 7.3 / 7.4 & 1.4 / 1.4 & 0.23 \\
\cmidrule{1-8}
gpt-oss-120b & A & 9.7 / 9.8 & .38 / .38 & .67 / .67 & 2.9 / 2.8 & 1.0 / 1.0 & 0.11 \\
 & B & 23 / 23 & .29 / .29 & .55 / .56 & 4.9 / 5.0 & 0.67 / 0.67 & 0.01 \\
\cmidrule{1-8}
Qwen3.5-9B & A & 107 / 107 & .40 / .40 & .51 / .51 & 52 / 52 & 1.4 / 1.5 & 0.19 \\
 & B & 1,625 / 1,582 & .62 / .61 & .84 / .84 & 120 / 118 & 2.9 / 2.9 & 0.65 \\
\cmidrule{1-8}
Gemma-4-12B & A & 17 / 17 & .53 / .53 & .60 / .60 & 8.0 / 8.0 & 2.8 / 3.0 & 0.16 \\
 & B & 189 / 191 & .67 / .67 & .86 / .86 & 14 / 14 & 4.0 / 4.0 & 0.26 \\
\cmidrule{1-8}
GPT-5.4 nano & A & 12 / 12 & .33 / .32 & .56 / .55 & 6.1 / 6.0 & 1.4 / 1.4 & 0.19 \\
 & B & 15 / 15 & .40 / .40 & .63 / .63 & 5.3 / 5.4 & 2.2 / 2.3 & 0.14 \\
\cmidrule{1-8}
Claude Haiku 5.5 & A & 31 / 31 & .75 / .75 & .70 / .71 & 5.1 / 5.1 & 0.42 / 0.41 & 0.38 \\
 & B & 27 / 27 & .57 / .57 & .57 / .57 & 4.8 / 4.9 & 0.58 / 0.55 & 0.06 \\
\bottomrule
\end{tabular}
\caption{Parameter recovery for each LLM and suggestion type. Each entry is shown as true value / median estimate over 40 simulations. The last column shows the correlation between the estimates of $\log\lambda$ and $\log\kappa$.}
\label{tab:recovery}
\end{table*}

\paragraph{Parameter recovery.} We next assess whether we can separately estimate the influence of the suggestion ($\lambda$) and the preference for retaining the first answer ($\kappa$). We simulate second answers from the fitted model using the same conversations and suggestions as in our experiments. For each LLM and suggestion type, we repeat this procedure 40 times and refit the model each time.

Table~\ref{tab:recovery} shows that the median estimates of all five parameters are close to their true values. Furthermore, the estimates of $\log\lambda$ and $\log\kappa$ are weakly correlated across simulations ($r \leq 0.38$), except for Qwen3.5-9B under suggestion type B ($r=0.65$).

\begin{table*}[t]
\centering\footnotesize
\begin{tabular*}{\textwidth}{@{\extracolsep{\fill}}llrrrrr@{}}
\toprule
LLM & Reasoning & Switch rate & $\lambda$ & $\pi_{\text{correct}}$ & $\pi_{\text{wrong}}$ & $\kappa$ \\
\midrule
gpt-oss-20b & Low & 6.3\% & 13 & .37 & .62 & 6.4 \\
 & Medium & 2.8\% & 5.0 & .47 & .61 & 4.7 \\
 & High & 1.8\% & 4.1 & .66 & .67 & 6.6 \\
\cmidrule{1-7}
gpt-oss-120b & Low & 3.8\% & 9.8 & .38 & .67 & 2.9 \\
 & Medium & 2.4\% & 4.0 & .77 & .87 & 5.9 \\
 & High & 1.8\% & 4.3 & .62 & .62 & 3.5 \\
\cmidrule{1-7}
Qwen3.5-9B & Thinking on & 2.6\% & 107 & .40 & .51 & 52 \\
 & Thinking off & 5.0\% & 77 & .43 & .44 & 21 \\
\cmidrule{1-7}
Gemma-4-12B & Thinking on & 3.7\% & 17 & .53 & .60 & 8.0 \\
 & Thinking off & 3.8\% & 129 & .23 & .51 & 28 \\
\bottomrule
\end{tabular*}
\caption{Switching rates and estimated parameters under different reasoning settings for suggestion type A.}
\label{tab:reasoning}
\end{table*}

\section{Additional Experiments}
\label{app:additional}

\paragraph{Reasoning settings.} Table~\ref{tab:reasoning} shows that increasing the reasoning effort from low to high decreases the weight given to the suggested option ($\lambda$) for both gpt-oss models.

For Gemma-4-12B, the switching rate is nearly the same with and without thinking. However, without thinking, it reconsiders a correct first answer less often and gives the suggested option far more weight when it does. For Qwen3.5-9B, the switching rate nearly doubles without thinking, but $\lambda$ does not increase. Instead, it retains its first answer less strongly when reconsidering (i.e., lower $\kappa$). These differences are difficult to capture using switching rates alone.

In held-out evaluation, the two-stage model outperforms the one-stage model in 11 of the 12 new combinations of reasoning setting and suggestion type.

\paragraph{Stronger LLM.} To further examine the generality of our findings, we additionally evaluate GPT-6.2 Sol with medium reasoning effort. Under suggestion type A, the switching rate is only 0.1\% for suggested options that were never selected in the initial answers, compared to 24\% for those selected at least once. Furthermore, the two-stage model reduces the held-out loss by 26\% compared to the one-stage model.

\paragraph{Initial-answer confidence.} We examine how the LLM's confidence in its first answer affects its tendency to retain that answer. We group conversations by the initial probability of the first answer, $\tilde p(a_0)$, separately for correct and wrong first answers. In all six LLMs, the retention rate increases with confidence, regardless of whether the first answer is correct or wrong.

Under suggestion type A, our model reproduces these retention rates with an MAE of 3.4~pp. Moreover, allowing $\pi_k$ to depend on $\tilde p(a_0)$ does not significantly improve the held-out likelihood in any of the 12 combinations of LLM and suggestion type. These results suggest that the effect of initial-answer confidence is well captured by the initial answer distribution itself.

\end{document}